\documentclass[letterpaper]{article} 
\usepackage[preprint]{aaai2027} 
\usepackage[hyphens]{url}  
\usepackage{graphicx} 
\usepackage{natbib}  
\usepackage{caption} 
\usepackage{algorithm}
\usepackage{algorithmic}
\usepackage{enumitem}
\usepackage{amsmath}
\usepackage{amssymb}
\usepackage{mathtools}
\usepackage{amsthm}
\usepackage{booktabs}
\usepackage{multirow} 
\usepackage{tabularx}
\usepackage{newfloat}
\usepackage{listings}
\DeclareCaptionStyle{ruled}{labelfont=normalfont,labelsep=colon,strut=off} 
\floatstyle{ruled}
\newfloat{listing}{tb}{lst}{}
\floatname{listing}{Listing}

\usepackage{booktabs}

\title{CrossSeg3D: Segment 3D Instances Online across Embodiments via \\Nonlinear Spatiotemporal State Estimation}
\author{
    Enze Zhu\textsuperscript{\rm 1,2,3}\thanks{Equal contribution.}~~
    Kan Wei\textsuperscript{\rm 1,2,3$*$}~~
    Yongkang Zou\textsuperscript{\rm 1,2,3$*$}~~
    Xuyang Li\textsuperscript{\rm 1,2,3}~~
    Luxiao Xu\textsuperscript{\rm 1,2,3}\\
    Yunfeng Wan\textsuperscript{\rm 1,2,3}~~
    Kaibo Yang\textsuperscript{\rm 1,2,3}~~
    Zhan Chen\textsuperscript{\rm 1,2}~~
    Xiaoxuan Liu\textsuperscript{\rm 1,2}\thanks{Corresponding author.}~~
    Lei Wang\textsuperscript{\rm 1,2}
}
\affiliations{
    \textsuperscript{\rm 1}Aerospace Information Research Institute, Chinese Academy of Sciences\\
    \textsuperscript{\rm 2}Key Laboratory of Target Cognition and Application Technology (TCAT)\\
    \textsuperscript{\rm 3}School of Electronic, Electrical and Communication Engineering, University of Chinese Academy of Sciences\\
    \{zhuenze23, weikan24, zouyongkang26\}@mails.ucas.ac.cn,~ liuxiaoxuan@aircas.ac.cn\\[0.5em]
    \textit{Accepted by AAAI 2027}
}

\begin{document}
\maketitle

\begin{abstract}
Online 3D instance segmentation equips embodied agents with incremental object-level understanding of 3D scenes, yet existing methods remain tailored to indoor scenarios. Across diverse embodiments deployed in confined indoor and open outdoor environments, sensing heterogeneity induces spatial scale variation in current instance measurements, while object motion misaligns memory states with these measurements, jointly compromising persistent instance modeling. To address these spatiotemporal challenges, we propose \textbf{CrossSeg3D}, the first unified framework for cross-embodied online 3D instance segmentation, which formulates instance evolution as nonlinear spatiotemporal state estimation. Specifically, grounded in scale-group invariance, the Spatial Measurement Calibrator (SMC) combines global canonicalization with local modulation to map scale-variant measurements into a common query space. Conditioned on these measurements, the Temporal State Predictor (TSP) predicts the motion-driven evolution of memory states under an advection--reaction prior before confidence-gated association and recurrent update. Extensive experiments establish CrossSeg3D as the new state-of-the-art across aerial, ground-level, and indoor scenarios, with unified cross-embodiment training further widening its margins over competing methods.
\end{abstract}

\begin{links}
    \link{Project}{https://enzezhu2001.github.io/CrossSeg3D}
\end{links}

\section{Introduction}\label{sec:intro}

Embodied agents rely on continuous perception to understand and interact with the 3D world~\citep{batra2020rearrangement,duan2022survey}. Online 3D instance segmentation supports this capability by incrementally recovering instance-level semantics and geometry from streaming observations, thereby underpinning embodied tasks such as indoor navigation~\citep{anderson2018evaluation,yin2024sgnav}, autonomous driving~\citep{song2019apollocar3d,kong2025multi}, and aerial exploration~\citep{wu2025aeroduo,ji2026cityavos}. These tasks span distinct embodied platforms with significantly different viewing geometries and sensing ranges, which raises a natural question: Can a unified framework support reliable online 3D instance segmentation across heterogeneous embodiments?

Most 3D instance segmentation methods, from bottom-up grouping~\citep{jiang2020pointgroup,vu2022softgroup} to query-based mask prediction~\citep{schult2023mask3d,kolodiazhnyi2024oneformer3d}, follow an offline paradigm that assumes access to pre-reconstructed scenes~\citep{graham20183d,dai2018scancomplete,choy2019mknet,liang2021instance,kolodiazhnyi2024top}. Such an assumption is incompatible with embodied deployment, where partial observations arrive sequentially and must be integrated into an evolving scene representation. Recent methods have therefore shifted toward online processing of streaming observations~\citep{xu2024online3d,xu2025embodiedsam,wang2025online,liu2026esampp}, yet their designs remain largely tailored to indoor sensing conditions.
\begin{figure}[t]
  \centering
  \includegraphics[width=\linewidth]{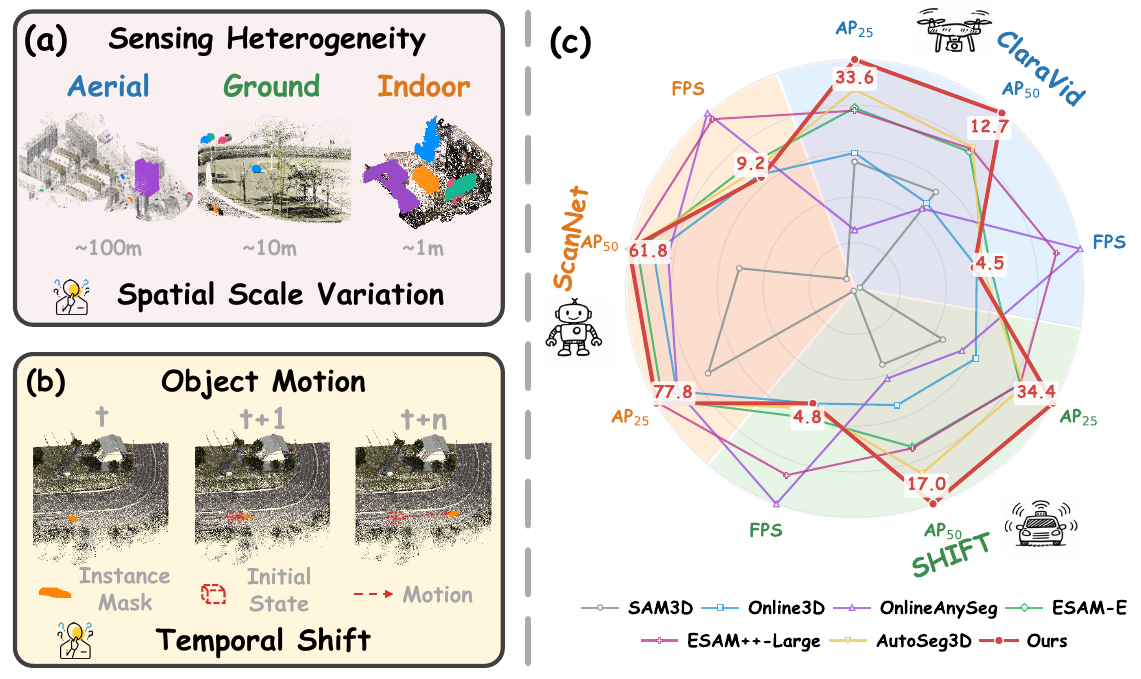}
  \caption{Cross-embodiment challenges and performance. (a) Sensing heterogeneity induces scale-variant query measurements. (b) Object motion causes temporal shift between query measurements and memory states. (c) Cross-scenario task performance profiles.}
  \label{fig:intro}
\end{figure}
Extending these methods across heterogeneous embodiments exposes two challenges, as illustrated in Figure~\ref{fig:intro}(a)--(b). Sensing heterogeneity induces spatial scale variation in instance observations, since viewing geometry and sensing range alter apparent object scale and depth distributions. Meanwhile, object motion in dynamic outdoor scenarios causes temporal shift between current instance observations and accumulated instance memory. These inconsistencies compromise query-to-memory association, allowing errors to propagate through recurrent updates. The online memory recursion has the structure of state estimation, with incoming instance queries serving as current measurements and accumulated instance memory retaining prior object estimates. Across embodiments, sensing heterogeneity makes the spatial observation relation nonlinear and scale-dependent, while object motion drives nonlinear temporal evolution of these estimates.

To address these challenges, we propose \textbf{CrossSeg3D}, the first unified framework for cross-embodied online 3D instance segmentation. Our framework formulates instance-memory evolution as nonlinear spatiotemporal state estimation, which operates through a ``calibrate--predict--associate--update'' cycle. Specifically, a \textbf{Spatial Measurement Calibrator (SMC)} derives an observation-wise scale reference to guide query-specific calibration, reducing scale-dependent discrepancies among query measurements under sensing heterogeneity. A \textbf{Temporal State Predictor (TSP)} predicts memory states based on these calibrated measurements to mitigate motion-induced temporal shift. Prediction confidence then moderates association between predicted memory states and calibrated measurements for the recurrent update of instance memory. As illustrated in Figure~\ref{fig:intro}(c), CrossSeg3D achieves consistent accuracy gains over competitors across aerial, ground-level, and indoor scenarios.

In summary, our key contributions are as follows:

\begin{itemize}

\item We formulate instance-memory evolution as nonlinear spatiotemporal state estimation and propose \textbf{CrossSeg3D}, the first unified framework for cross-embodied online 3D instance segmentation.

\item We introduce a \textbf{Spatial Measurement Calibrator (SMC)} to mitigate sensing-induced scale variation in query measurements through global scale canonicalization and local query modulation.

\item We design a \textbf{Temporal State Predictor (TSP)} to mitigate motion-induced temporal shift by predicting the evolution of memory states under an advection--reaction prior before confidence-gated association.

\item Experiments on ClaraVid, SHIFT, and ScanNet establish CrossSeg3D as the state-of-the-art, with accuracy gains of 4.4/2.5, 5.1/2.4, and 0.4/0.3 points, respectively. Under unified cross-embodiment training, CrossSeg3D retains 83.8--96.9\% of the scenario-specific accuracy, further consolidating its advantage over competing methods.

\end{itemize}

\section{Related Work}\label{sec:relatedwork}

\subsubsection{3D Segmentation across Diverse Scenarios.}
3D segmentation has expanded from indoor RGB-D scenes to ground-level driving and aerial perception. Indoor research spans RGB-D images, sequences, and reconstructed meshes through SUN RGB-D~\citep{song2015sun}, SceneNN~\citep{hua2016scenenn}, ScanNet~\citep{dai2017scannet}, and Replica~\citep{straub2019replica}, with cluttered scenes requiring fine-grained geometric and appearance cues. Ground-level benchmarks, including SemanticKITTI~\citep{behley2019semantickitti}, Panoptic nuScenes~\citep{fong2022panoptic}, and KITTI-360~\citep{liao2022kitti}, target large-scale urban scenes using sequential LiDAR or multimodal observations with semantic or panoptic annotations, where sparse measurements and dynamic agents challenge spatial and temporal consistency. Aerial benchmarks, including SenSatUrban~\citep{hu2021towards}, UAVScenes~\citep{wang2025uavscenes}, and ClaraVid~\citep{beche2025claravid}, extend segmentation to urban-scale point clouds and multimodal UAV observations, introducing oblique viewing geometries, long sensing ranges, and pronounced scale variation. Although these scenario-specific benchmarks have advanced 3D scene understanding, shared online instance modeling across heterogeneous sensing conditions remains underexplored. CrossSeg3D addresses this gap through a common cross-embodied formulation spanning aerial, ground-level, and indoor perception.

\begin{figure*}[t]
  \centering
  \includegraphics[width=\linewidth]{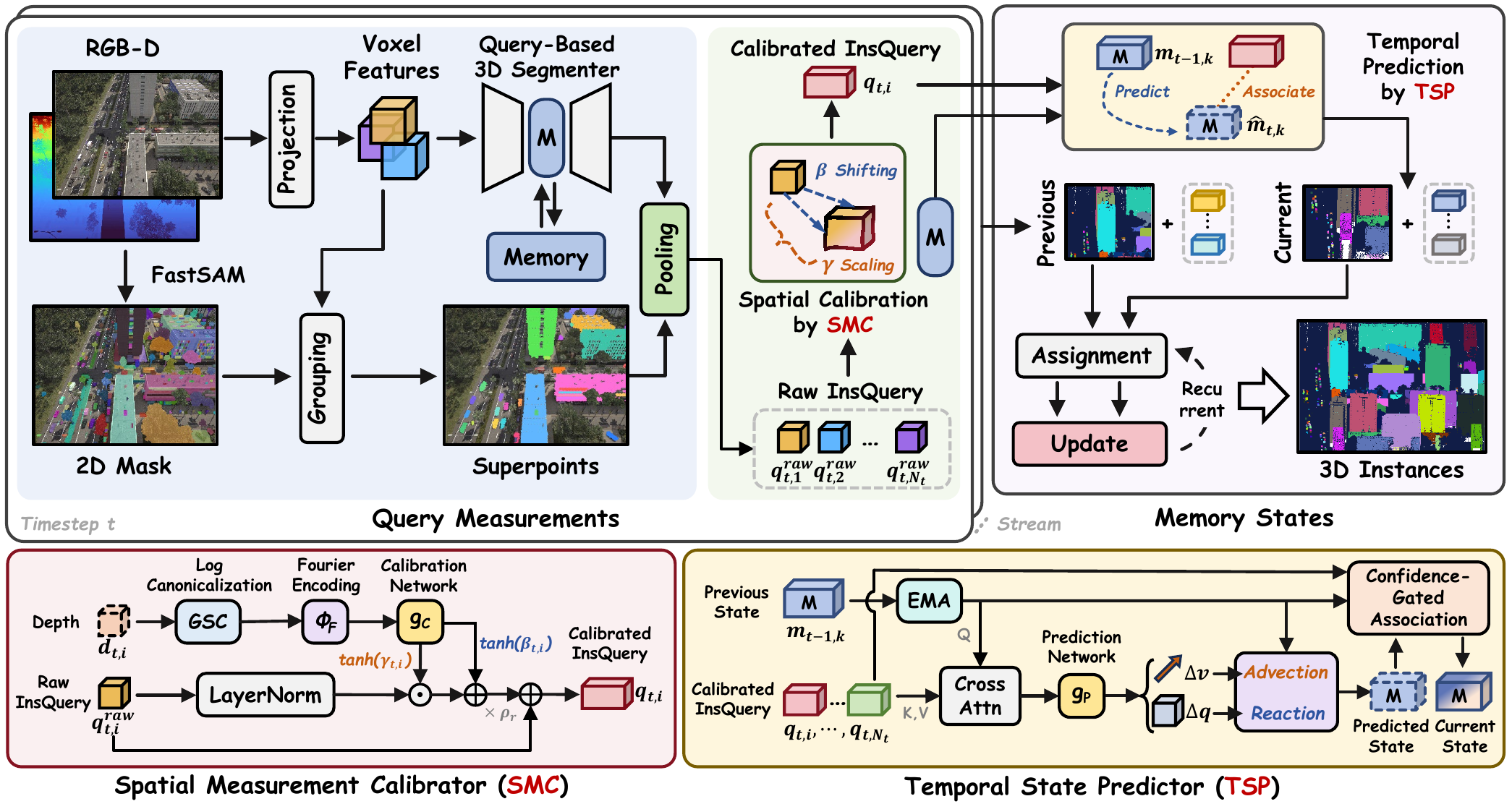}
  \caption{Overview of CrossSeg3D. Given an RGB-D stream, CrossSeg3D follows a ``calibrate--predict--associate--update'' cycle in which SMC calibrates incoming query measurements, TSP predicts memory states, and associated states recurrently update a 3D instance memory. GSC and EMA denote Global Scale Canonicalization and Ego-Motion Alignment, respectively.}
  \label{fig:overview}
\end{figure*}

\subsubsection{Online 3D Instance Segmentation.}
Online 3D instance segmentation incrementally consolidates partial RGB-D observations into 3D instances while maintaining their identities over time. Adjacent work on online 3D semantic segmentation integrates inter-frame evidence over reconstructed geometry~\citep{zhang2020fusion,huang2021supervoxel}, while persistent scene representations support continuous reconstruction~\citep{wang2025cut3r} or open-vocabulary semantic mapping~\citep{yamazaki2024open}. Neither line targets persistent instance identity maintenance across heterogeneous embodiments. Training-free methods lift and merge per-view masks: SAM3D~\citep{yang2023sam3d} iteratively fuses SAM masks in 3D, whereas OnlineAnySeg~\citep{tang2025onlineanyseg} accelerates spatial-overlap queries through voxel hashing. Learned approaches instead aggregate features or queries over time. Online3D~\citep{xu2024online3d} adapts offline 3D models to streaming input through memory-based feature aggregation, while ESAM~\citep{xu2025embodiedsam} lifts 2D masks into 3D-aware queries for real-time segmentation. ESAM++~\citep{liu2026esampp} replaces ESAM's sparse 3D U-Net with a lightweight feature pyramid for edge deployment, and AutoSeg3D~\citep{wang2025online} casts online segmentation as instance tracking with long- and short-term query memory. Although these methods improve online merging, temporal consistency, or efficiency, they primarily target indoor sensing conditions. CrossSeg3D instead formulates cross-embodied online 3D instance segmentation as nonlinear spatiotemporal state estimation, calibrating scale-variant query measurements and predicting memory states before association and update.

\section{Method}\label{sec:method}

\subsection{Overall Architecture}

Cross-embodied online 3D instance segmentation requires scale-variant query measurements to be reliably integrated into evolving memory states. Therefore, our CrossSeg3D formulates this process as nonlinear spatiotemporal state estimation, in which calibrated measurements condition the prediction of memory states before association and subsequent update, forming a ``calibrate--predict--associate--update'' cycle. As illustrated in Figure~\ref{fig:overview}, at each timestep $t$, CrossSeg3D processes an incoming posed RGB-D observation to incrementally update the 3D instance masks. Specifically, a query-based segmenter first extracts $N_t$ raw query measurements $\{(q^{\mathrm{raw}}_{t,i},c_{t,i})\}_{i=1}^{N_t}$ and a valid-depth set $\mathcal{D}_t=\{d_{t,i}\mid i\in\Omega_t\}$, where $q^{\mathrm{raw}}_{t,i}$ denotes the $i$-th raw query, $c_{t,i}\in\mathbb{R}^3$ is its 3D center, and $d_{t,i}=\sum_{p\in\mathcal{P}_{t,i}}d_p/|\mathcal{P}_{t,i}|$ is the mean camera-frame depth of its supporting superpoint $\mathcal{P}_{t,i}$, where $\Omega_t$ indexes valid-depth measurements. Using $\mathcal{D}_t$, the \textbf{Spatial Measurement Calibrator} (SMC; Sec.~\ref{smc_method}) then maps the raw queries to calibrated measurements $\mathcal{Q}_t=\{(q_{t,i},c_{t,i})\}_{i=1}^{N_t}$. For temporal prediction, CrossSeg3D maintains previous memory $\mathcal{M}_{t-1}$ as a set of memory states, each storing a 3D instance memory and its velocity encoding the motion trend. Conditioned on $\mathcal{Q}_t$, the \textbf{Temporal State Predictor} (TSP; Sec.~\ref{tsp_method}) advances $\mathcal{M}_{t-1}$ before query-to-memory association. The assigned measurements then update their associated memory states, yielding current memory $\mathcal{M}_t$.

\subsection{Spatial Measurement Calibrator}\label{smc_method}

Sensing heterogeneity across embodiments induces spatial scale variation in query measurements, reducing their consistency across observations. We therefore introduce a \textbf{Spatial Measurement Calibrator (SMC)} that factors out global sensing-range shifts through observation-wise scale canonicalization and uses the resulting scale reference to modulate individual queries, placing scale-variant measurements from diverse embodiments into a common query space.

\paragraph{Global Scale Canonicalization.}
We model the dominant global component of sensing-range variation with the positive scale group~\cite{sosnovik2020scale}, whose transformations scale depth as $d'_{t,i}=\alpha d_{t,i}$ for $\alpha>0$ and $i\in\Omega_t$. Taking logarithms then converts this common scaling into an additive shift since $\log d'_{t,i}=\log d_{t,i}+\log\alpha$, allowing observation-wise centering to remove the shared range component~\cite{lindeberg1993effective}. Accordingly, SMC maps $d_{t,i}$ to a log-scale variable $\ell_{t,i}=\log(\max(d_{t,i},\epsilon_d))$. For $\Omega_t\neq\varnothing$, we compute the observation-wise mean $\bar{\ell}_t=\sum_{j\in\Omega_t}\ell_{t,j}/|\Omega_t|$ and variance $\sigma_t^2=\sum_{j\in\Omega_t}(\ell_{t,j}-\bar{\ell}_t)^2/|\Omega_t|$ before canonicalizing each log-depth as
\begin{equation}
\tilde{\ell}_{t,i}
=
\operatorname{clip}
\left(
\frac{\ell_{t,i}-\bar{\ell}_t}
{\sqrt{\sigma_t^2+\epsilon_\sigma}},
b_\ell
\right),
\end{equation}
where $\epsilon_d=10^{-4}$ keeps the logarithm argument positive and numerically stable, $\epsilon_\sigma=10^{-6}$ stabilizes normalization when the variance approaches zero, and $\operatorname{clip}(x,r)$ restricts $x$ to $[-r,r]$, with $b_\ell=5$ setting the clipping bound. For retained measurements satisfying $d_{t,i},d'_{t,i}>\epsilon_d$, the depth lower bound is inactive and only safeguards against degenerate near-zero values. Assuming that $\Omega_t$ remains unchanged under this global sensing-range scaling, the corresponding log-depth variables and statistics transform as
\begin{equation}
\begin{gathered}
\ell'_{t,i}
=
\ell_{t,i}+\log\alpha,~~
\bar{\ell}'_t
=
\bar{\ell}_t+\log\alpha,~~
{\sigma'_t}^{2}
=
\sigma_t^2,
\\
\Longrightarrow~~
\tilde{\ell}'_{t,i}
=
\tilde{\ell}_{t,i}.
\end{gathered}
\end{equation}
Consequently, under these conditions, $\tilde{\ell}_{t,i}$ is invariant to global sensing-range scaling while retaining the normalized query-wise depth variation for subsequent local modulation.

\paragraph{Local Query Modulation.}
The canonicalized log-depth $\tilde{\ell}_{t,i}$ is encoded by $\phi_F$ with $N_d$ dyadic Fourier bands~\cite{tancik2020fourier}. Then, a calibration network $g_C$ predicts the feature-wise multiplicative and additive modulation coefficients $\gamma_{t,i}$ and $\beta_{t,i}$, respectively, as $(\gamma_{t,i},\beta_{t,i})=g_C(\phi_F(\tilde{\ell}_{t,i}))$~\cite{perez2018film}. These coefficients modulate the raw query through a residual update:
\begin{equation}
\begin{gathered}
q_{t,i}
=
q^{\mathrm{raw}}_{t,i}
+
\rho_r\delta_{t,i},
\\
\delta_{t,i}
=
\tanh(\gamma_{t,i})
\odot
\operatorname{LayerNorm}(q^{\mathrm{raw}}_{t,i})
+
\tanh(\beta_{t,i}),
\end{gathered}
\end{equation}
where $\delta_{t,i}$ denotes the calibration residual, $\rho_r$ controls the magnitude of residual correction, and $\odot$ denotes element-wise multiplication. Since $\gamma_{t,i}$ and $\beta_{t,i}$ depend on the canonicalized scale coordinate, the resulting correction calibrates the raw query against the global scale reference, while $\tanh$ bounds the multiplicative and additive modulation. To preserve the base segmenter's query space at the start of training, the final projection of $g_C$ is zero-initialized, such that SMC initially reduces to an identity mapping. For $i\notin\Omega_t$, SMC bypasses the modulation and retains $q_{t,i}=q^{\mathrm{raw}}_{t,i}$. When $\Omega_t=\varnothing$, this fallback applies to all queries.

\subsection{Temporal State Predictor}\label{tsp_method}

Direct query-to-memory association implicitly favors approximate instance stationarity, a condition readily disrupted by object motion in cross-embodied scenarios. The consequent temporal shift misaligns memory states with current measurements, allowing association errors to accumulate through recurrent memory updates. Therefore, we design a \textbf{Temporal State Predictor (TSP)} that conditions state prediction on the SMC-calibrated measurements before association. Specifically, drawing on characteristic advection~\cite{stam1999stable}, TSP realizes the state-prediction operator $\mathcal{F}_S:(\mathcal{M}_{t-1},\mathcal{Q}_t)\mapsto\widehat{\mathcal{M}}_t$ with an advection--reaction prior that models the temporal evolution of memory states by coupling motion-driven propagation with query-feature evolution. Here, $x\in\mathbb{R}^3$ denotes a 3D location, $f:\mathbb{R}^3\times\mathbb{R}\rightarrow\mathbb{R}^D$ denotes a query-feature field, and $\psi$ denotes the learnable parameters of the motion field $v_\psi(x,t\mid\mathcal{Q}_t)\in\mathbb{R}^3$ and source term $r_\psi(f(x,t)\mid\mathcal{Q}_t)\in\mathbb{R}^D$ governing query-feature evolution. The corresponding field dynamics and characteristic system are given by
\begin{equation}
\begin{gathered}
\frac{\partial f(x,t)}{\partial t}
+
v_\psi(x,t\mid\mathcal{Q}_t)^{\top}
\nabla_x f(x,t)
=
r_\psi(f(x,t)\mid\mathcal{Q}_t),\\
\dot{x}(t)
=
v_\psi(x(t),t\mid\mathcal{Q}_t),
\frac{\mathrm{d}}{\mathrm{d}t}f(x(t),t)
=
r_\psi(f(x(t),t)\mid\mathcal{Q}_t).
\end{gathered}
\end{equation}
The characteristic equations jointly describe the evolution of an instance center and its query feature. Conditioning the vector field on $\mathcal{Q}_t$ over one inter-frame interval, a first-order characteristic step approximates the center and query-feature increments as $\Delta t\,v_\psi$ and $\Delta t\,r_\psi$, respectively, with an $O(\Delta t^2)$ local truncation error under smooth dynamics. Since TSP predicts only between consecutive observations and bounds both increments as described below, this first-order step provides a controlled local approximation for pre-association prediction.

\paragraph{Advection--Reaction State Prediction.}
For each memory state $m_{t-1,k}=(q^{\mathrm{mem}}_{t-1,k},c^{\mathrm{mem}}_{t-1,k},v^{\mathrm{mem}}_{t-1,k})\in\mathcal{M}_{t-1}$, inter-frame ego-motion compensation transforms its center and velocity into the current-frame priors $c^0_{t,k}$ and $v^0_{t,k}$. To condition state prediction on $\mathcal{Q}_t$ without committing to a hard association, TSP encodes each query--center pair as $\bar q=\operatorname{LayerNorm}(q)+e(c)$, where $e(\cdot)$ denotes a learned 3D center encoding. Cross-attention uses the memory token $\bar q^0_{t,k}$ from $(q^{\mathrm{mem}}_{t-1,k},c^0_{t,k})$ as the query and the measurement tokens $\{\bar q_{t,i}\}_{i=1}^{N_t}$ from $\mathcal{Q}_t$ as keys and values, producing the contextualized memory token $h_{t,k}$ after residual addition and normalization. A prediction network $g_P$ then fuses $\bar q^0_{t,k}$, $h_{t,k}$, and $v^0_{t,k}$ into a prediction feature $u_{t,k}$, from which two heads estimate bounded velocity and query residuals:
\begin{equation}
\begin{gathered}
u_{t,k}
=
g_P(\bar q^0_{t,k},h_{t,k},v^0_{t,k}),\\
(\Delta v_{t,k},\Delta q_{t,k})
=
\bigl(
b_v\tanh(g_v(u_{t,k})),
b_q\tanh(g_{\Delta q}(u_{t,k}))
\bigr).
\end{gathered}
\end{equation}
The heads $g_v$ and $g_{\Delta q}$ predict a correction to the characteristic velocity and a step-integrated reaction increment approximating $\Delta t\,r_\psi$, respectively, with $b_v$ and $b_q$ imposing component-wise bounds. The same feature yields prediction confidence $\eta_{t,k}=\eta_{\min}+(1-\eta_{\min})\operatorname{sigmoid}(g_\eta(u_{t,k}))$ and query gate $\xi_{t,k}=\operatorname{sigmoid}(g_\xi(u_{t,k}))$. The influence of $\eta_{t,k}$ on state prediction is introduced through a scheduled coefficient $\chi_{t,k}=1-\alpha_{\mathrm{conf}}(1-\operatorname{sg}(\eta_{t,k}))$, where $\eta_{\min}$ is the confidence floor, $\operatorname{sg}$ denotes stop-gradient, and $\alpha_{\mathrm{conf}}\in[0,1]$ is linearly ramped after warm-up. The predicted state is then obtained as
\begin{equation}
\begin{gathered}
\hat q^{\mathrm{mem}}_{t,k}
=
q^{\mathrm{mem}}_{t-1,k}
+
\chi_{t,k}\xi_{t,k}\Delta q_{t,k},\\
\hat c^{\mathrm{mem}}_{t,k}
=
c^0_{t,k}
+
\chi_{t,k}\operatorname{nclip}
(\hat v^{\mathrm{mem}}_{t,k}\Delta t,b_c),\\
\hat v^{\mathrm{mem}}_{t,k}
=
v^0_{t,k}
+
\chi_{t,k}\Delta v_{t,k},
\end{gathered}
\end{equation}
where $\Delta t=1$ denotes one processed observation interval, $b_c=0.20\,\mathrm{m}$ bounds the center displacement, and $\operatorname{nclip}(x,r)$ restricts $\lVert x\rVert_2$ to at most $r$. The scheduled coefficient $\chi_{t,k}$ moderates this local step, while $\operatorname{nclip}(\hat v^{\mathrm{mem}}_{t,k}\Delta t,b_c)$ and $\xi_{t,k}\Delta q_{t,k}$ realize its bounded characteristic and reaction increments, respectively. Collecting these states yields $\widehat{\mathcal{M}}_t$. We regularize velocity deviations from the aligned prior through the smoothness loss $\mathcal{L}_{\mathrm{sm}}$. With zero-initialized residual heads, TSP initially preserves the query and advances the ego-motion-aligned center via a constrained constant-velocity step. At initialization, when $v^0_{t,k}=0$, this update reduces to an identity mapping.

\paragraph{Confidence-Gated State Association.}
Although $\widehat{\mathcal{M}}_t$ reduces temporal shift, prediction reliability varies with the available motion evidence. For memory state $k$, the prediction confidence $\eta_{t,k}$ therefore acts as a soft association gate that interpolates between the affinity $\widehat A_{t,i,k}$ computed from the predicted state and its aligned-prior counterpart $A^0_{t,i,k}$:
\begin{equation}
A_{t,i,k}
=
\eta_{t,k}\widehat A_{t,i,k}
+
(1-\eta_{t,k})A^0_{t,i,k}.
\end{equation}
High-confidence predictions thus dominate the association, whereas low-confidence predictions shift the affinity toward the aligned prior. Following the baseline~\cite{wang2025online}, the Hungarian algorithm establishes one-to-one query-to-memory associations by maximizing the total gated affinity. Each assigned measurement then updates its associated memory state through count-weighted averaging. Let $n_{t-1,k}$ denote the number of measurements accumulated by memory state $k$ and $\rho_{t,k}=1/(n_{t-1,k}+1)$ the corresponding update rate. For an assignment $(i,k)$, the observation-derived velocity is $v^{\mathrm{obs}}_{t,i,k}=(c_{t,i}-c^0_{t,k})/\Delta t$, and the memory state is updated component-wise as
\begin{equation}
m_{t,k}
=
(1-\rho_{t,k})
\bigl(
q^{\mathrm{mem}}_{t-1,k},
c^0_{t,k},
\hat v^{\mathrm{mem}}_{t,k}
\bigr)
+
\rho_{t,k}
\bigl(
q_{t,i},
c_{t,i},
v^{\mathrm{obs}}_{t,i,k}
\bigr).
\end{equation}
This update yields $m_{t,k}\in\mathcal{M}_t$ and increments its observation count to $n_{t,k}=n_{t-1,k}+1$. The predicted query and center guide association without entering persistent memory, while the velocity retains the predicted motion trend after correction by the displacement. Unassigned measurements initialize new memory states with zero velocity.

\subsection{Spatiotemporal Two-Stage Training}\label{two_stage}

CrossSeg3D adopts a spatial-to-temporal two-stage training protocol with FastSAM~\citep{zhao2023fast} frozen throughout. The spatial stage optimizes the 3D segmenter and SMC on single-view RGB-D observations using a standard instance segmentation objective:
\begin{equation}
\mathcal{L}_{\mathrm{spa}}
=
\mathcal{L}_{\mathrm{seg}}
=
\lambda_{\mathrm{cls}}\mathcal{L}_{\mathrm{cls}}
+
\lambda_{\mathrm{bce}}\mathcal{L}_{\mathrm{bce}}
+
\lambda_{\mathrm{dice}}\mathcal{L}_{\mathrm{dice}},
\end{equation}
where $\mathcal{L}_{\mathrm{cls}}$, $\mathcal{L}_{\mathrm{bce}}$, and $\mathcal{L}_{\mathrm{dice}}$ denote the classification cross-entropy, mask binary cross-entropy, and mask Dice losses, respectively. The temporal stage then freezes SMC and optimizes TSP with the remaining trainable components on streaming RGB-D clips, using consecutive observations to supervise state prediction. The temporal objective is
\begin{equation}
\mathcal{L}_{\mathrm{temp}}
=
\mathcal{L}_{\mathrm{seg}}
+
\lambda_{\mathrm{ctr}}\mathcal{L}_{\mathrm{ctr}}
+
\lambda_{\mathrm{qry}}\mathcal{L}_{\mathrm{qry}}
+
\lambda_{\mathrm{sm}}\mathcal{L}_{\mathrm{sm}}
+
\lambda_{\eta}\mathcal{L}_{\mathrm{conf}},
\end{equation}
where $\mathcal{L}_{\mathrm{seg}}$ supervises current instance predictions, while $\mathcal{L}_{\mathrm{ctr}}$ and $\mathcal{L}_{\mathrm{qry}}$ supervise the centers and queries of predicted memory states. $\mathcal{L}_{\mathrm{sm}}$ regularizes deviations from the aligned velocity prior, and $\mathcal{L}_{\mathrm{conf}}$ discourages confidence collapse. The center, query, and smoothness losses are weighted by $w^\eta_{t,k}=\underline{w}_{\eta}+(1-\underline{w}_{\eta})\chi_{t,k}$, where $\underline{w}_{\eta}$ controls the confidence-independent weight floor. This separation mirrors CrossSeg3D's estimator decomposition: the spatial stage learns measurement calibration, whereas the temporal stage fixes SMC and learns state evolution for query-to-memory association and recurrent update.

\section{Experiments}\label{sec:exp}

\begin{table*}[t]
\centering
\begin{tabular*}{\textwidth}{
    @{\hspace{5pt}\extracolsep{\fill}}
    l|ccc|ccc|ccc
    @{\hspace{5pt}}
}
    \toprule

    \multirow{2}{*}{\textbf{Method}}
    & \multicolumn{3}{c|}{\textbf{ClaraVid}}
    & \multicolumn{3}{c|}{\textbf{SHIFT}}
    & \multicolumn{3}{c}{\textbf{ScanNet}} \\
    \cmidrule(r){2-4}
    \cmidrule(r){5-7}
    \cmidrule(r){8-10}

    & AP$_{25}$ $\uparrow$
    & AP$_{50}$ $\uparrow$
    & FPS $\uparrow$
    & AP$_{25}$ $\uparrow$
    & AP$_{50}$ $\uparrow$
    & FPS $\uparrow$
    & AP$_{25}$ $\uparrow$
    & AP$_{50}$ $\uparrow$
    & FPS $\uparrow$ \\

    \midrule
    SAM3D
    & 18.6 & 7.0 & 0.2
    & 15.3 & 6.0 & 0.1
    & 57.5 & 31.6 & 0.8 \\

    Online3D
    & 19.9 & 6.2 & 4.6
    & 21.0 & 9.2 & 4.8
    & 69.8 & 55.1 & 9.4 \\

    OnlineAnySeg
    & 8.6 & 5.8 & \textbf{8.5}
    & 18.6 & 7.1 & \textbf{9.0}
    & 69.5 & 51.1 & \textbf{14.5} \\

    ESAM-E
    & 26.5 & 9.9 & 5.1
    & 28.7 & 12.5 & 5.4
    & 75.4 & 59.5 & 10.3 \\

    ESAM++-Large
    & 26.1 & 10.1 & 7.6
    & 28.7 & 12.6 & 7.8
    & 77.4 & 61.5 & 14.0 \\

    AutoSeg3D
    & 29.2 & 10.2 & 4.8
    & 29.3 & 14.6 & 5.0
    & 77.3 & 61.5 & 9.8 \\

    \midrule
    \textbf{CrossSeg3D (Ours)}
    & \textbf{33.6} & \textbf{12.7} & 4.5
    & \textbf{34.4} & \textbf{17.0} & 4.8
    & \textbf{77.8} & \textbf{61.8} & 9.2 \\

    \bottomrule
\end{tabular*}
\caption{Online 3D instance segmentation results across different scenarios. ClaraVid, SHIFT, and ScanNet represent UAV-based aerial, UGV-based ground-level, and indoor robotic scenarios, respectively. For fair comparison, we report reproduced results for each method. The best results are highlighted in \textbf{bold}.}
\label{tab:main}
\end{table*}

\begin{table*}[t]
\centering
\begin{tabular*}{\textwidth}{
    @{\hspace{5pt}\extracolsep{\fill}}
    l|cc|cc|cc
    @{\hspace{5pt}}
}
    \toprule

    \multirow{2}{*}{\textbf{Method}}
    & \multicolumn{2}{c|}{\textbf{Unified $\rightarrow$ ClaraVid}}
    & \multicolumn{2}{c|}{\textbf{Unified $\rightarrow$ SHIFT}}
    & \multicolumn{2}{c}{\textbf{Unified $\rightarrow$ ScanNet}} \\
    \cmidrule(r){2-3}
    \cmidrule(r){4-5}
    \cmidrule(r){6-7}

    & AP$_{25}$/$\mathrm{Ret}_{25}$ $\uparrow$
    & AP$_{50}$/$\mathrm{Ret}_{50}$ $\uparrow$
    & AP$_{25}$/$\mathrm{Ret}_{25}$ $\uparrow$
    & AP$_{50}$/$\mathrm{Ret}_{50}$ $\uparrow$
    & AP$_{25}$/$\mathrm{Ret}_{25}$ $\uparrow$
    & AP$_{50}$/$\mathrm{Ret}_{50}$ $\uparrow$ \\

    \midrule
    Online3D
    & 12.4 / 62.3
    & 3.7 / 59.7
    & 13.5 / 64.3
    & 5.4 / 58.7
    & 45.0 / 64.5
    & 38.3 / 69.5 \\

    ESAM-E
    & 22.8 / 86.0
    & 8.8 / 88.9
    & 23.6 / 82.2
    & 10.2 / 81.6
    & 57.6 / 76.4
    & 42.9 / 72.1 \\

    ESAM++-Large
    & 21.9 / 83.9
    & 8.6 / 85.1
    & 23.8 / 82.9
    & 10.9 / 86.5
    & 60.3 / 77.9
    & 46.2 / 75.1 \\

    AutoSeg3D
    & 24.1 / 82.5
    & 9.0 / 88.2
    & 24.4 / 83.3
    & 11.5 / 78.8
    & 62.7 / 81.1
    & 50.4 / 82.0 \\

    \midrule
    \textbf{Ours}
    & \textbf{32.5 / 96.7}
    & \textbf{12.3 / 96.9}
    & \textbf{32.6 / 94.8}
    & \textbf{16.0 / 94.1}
    & \textbf{65.2 / 83.8}
    & \textbf{55.0 / 89.0} \\

    \bottomrule
\end{tabular*}
\caption{Unified cross-embodiment training results. For each \textbf{trainable} method, a spatial-stage model is jointly optimized across all datasets, after which the temporal stage is fine-tuned separately for each scenario. The best results are highlighted in \textbf{bold}.}
\label{tab:cross_embodiment}
\end{table*}

\subsection{Experimental Settings}

\paragraph{Datasets.}
We evaluate different methods on ClaraVid~\citep{beche2025claravid}, SHIFT~\citep{sun2022shift}, and ScanNet~\citep{dai2017scannet}. ClaraVid comprises 8 large-scale UAV-perspective scenes covering static buildings and dynamic pedestrians and vehicles. We select 500 SHIFT sequences with 6 dynamic classes under diverse conditions. ScanNet contains 1,513 indoor scenes spanning 18 common indoor object classes. All datasets are converted into continuous RGB-D streams with aligned scene-level 3D annotations.

\paragraph{Implementations.}
Training and evaluation are conducted on 4$\times$ RTX 6000 Ada 48GB GPUs, while inference speed is measured on a single RTX 4090 24GB GPU. The per-GPU spatial/temporal batch sizes are 8/1, 8/1, and 64/8 for ClaraVid, SHIFT, and ScanNet, respectively. Each stage is trained for up to 128 epochs using AdamW with a learning rate of $10^{-4}$ and weight decay of $0.05$. Early stopping is triggered after 20 epochs without improvement. SMC uses $N_d=10$ Fourier depth bands and a residual-update coefficient $\rho_r=0.05$. TSP uses a confidence-weight lower bound $\underline{w}_{\eta}=0.6$ and a confidence-loss weight $\lambda_{\eta}=0.010$.

\paragraph{Metrics.}
We report Average Precision (AP) at 3D mask Intersection-over-Union (IoU) thresholds of 0.25 and 0.50 as AP$_{25}$ and AP$_{50}$, respectively. Inference efficiency is measured in frames per second (FPS). $\mathrm{Ret}=\mathrm{AP}^{\mathrm{uni}}/\mathrm{AP}^{\mathrm{spec}}$ quantifies the percentage of performance retained under unified training. AP and $\mathrm{Ret}$ are reported as percentages.

\begin{table}[t]
\centering
\begin{tabularx}{0.85\linewidth}{
    @{\hspace{3pt}}
    l|
    >{\centering\arraybackslash}X
    >{\centering\arraybackslash}X|
    >{\centering\arraybackslash}X
    >{\centering\arraybackslash}X
    @{\hspace{3pt}}
}
\toprule
\textbf{Dataset}
& \textbf{SMC}
& \textbf{TSP}
& AP$_{25}\uparrow$
& AP$_{50}\uparrow$ \\
\midrule

\multirow{4}{*}{ClaraVid}
& -- & -- & 29.2 & 10.2 \\
& \checkmark & -- & 33.2 & 12.3 \\
& -- & \checkmark & 33.1 & 12.1 \\
& \checkmark & \checkmark
& \textbf{33.6} & \textbf{12.7} \\

\midrule
\multirow{4}{*}{SHIFT}
& -- & -- & 29.3 & 14.6 \\
& \checkmark & -- & 33.8 & 16.6 \\
& -- & \checkmark & 33.6 & 16.3 \\
& \checkmark & \checkmark
& \textbf{34.4} & \textbf{17.0} \\

\midrule
\multirow{4}{*}{ScanNet}
& -- & -- & 77.3 & 61.5 \\
& \checkmark & -- & 77.6 & 61.7 \\
& -- & \checkmark & 77.5 & 61.5 \\
& \checkmark & \checkmark
& \textbf{77.8} & \textbf{61.8} \\

\bottomrule
\end{tabularx}
\caption{Ablation of the two key components of CrossSeg3D. The best results are highlighted in \textbf{bold}.}
\label{tab:ablation}
\end{table}

\subsection{Main Results}

\paragraph{Comparison with State-of-the-Art Methods.}
We compare our CrossSeg3D with open-source state-of-the-art methods, including SAM3D~\citep{yang2023sam3d}, Online3D~\citep{xu2024online3d}, OnlineAnySeg~\citep{tang2025onlineanyseg}, ESAM-E~\citep{xu2025embodiedsam}, ESAM++-Large~\citep{liu2026esampp}, and AutoSeg3D~\citep{wang2025online}. As reported in Table~\ref{tab:main}, CrossSeg3D achieves the highest accuracy across all datasets. Its advantages are most pronounced in the underexplored outdoor scenarios, with AP$_{25}$/AP$_{50}$ gains of 4.4/2.5 and 5.1/2.4 points, respectively. These margins correspond to relative improvements of 15.1--24.5\% over AutoSeg3D, the strongest baseline. CrossSeg3D delivers these gains with at most a 6.3\% FPS reduction relative to AutoSeg3D, preserving competitive efficiency. On the conventional indoor dataset, CrossSeg3D likewise preserves the best performance owing to our cross-embodiment unified design.

\paragraph{Unified Training Results.}
Each trainable method jointly optimizes one spatial-stage model across all datasets before dataset-specific temporal fine-tuning. This separation accommodates cross-dataset differences in temporal evidence density and motion statistics during recurrent optimization. As shown in Table~\ref{tab:cross_embodiment}, CrossSeg3D outperforms all trainable competitors while retaining 83.8--96.9\% of its scenario-specific accuracy. Compared with scenario-specific training, its AP$_{25}$/AP$_{50}$ margins over AutoSeg3D further widen to 8.4/3.3, 8.2/4.5, and 2.5/4.6 points on ClaraVid, SHIFT, and ScanNet, respectively. These widened margins and the highest retention establish CrossSeg3D's cross-embodiment advantage and validate SMC as a shared spatial calibrator.

\begin{figure}[t]
  \centering
  \includegraphics[width=1.0\linewidth]{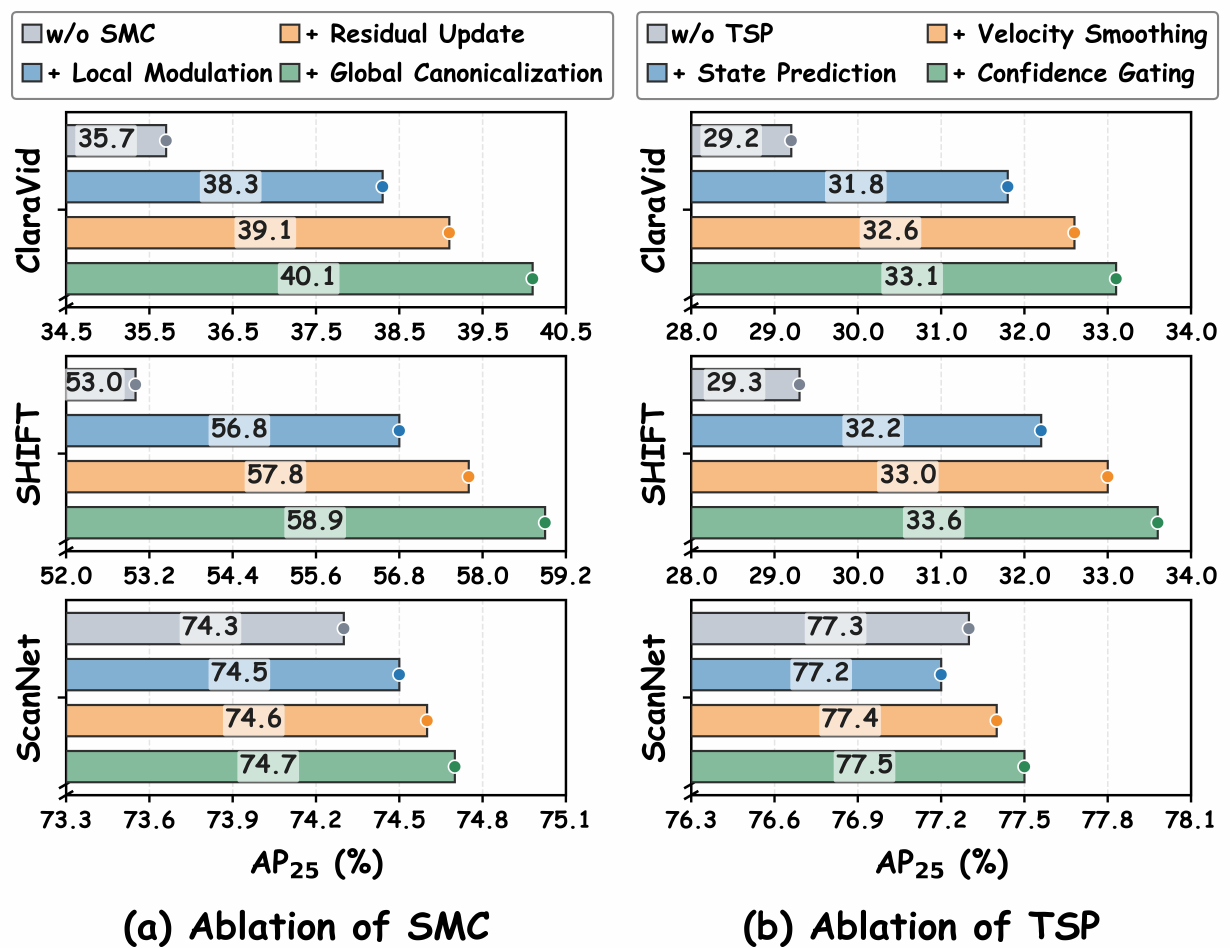}
   \caption{Fine-grained ablations of SMC and TSP measured by AP$_{25}$. (a) Incremental SMC ablation in spatial training. (b) Incremental TSP ablation in temporal training.}
  \label{fig:ablation}
\end{figure}

\subsection{Ablation Studies}

For ablation studies, we use AutoSeg3D as the common baseline and add SMC and TSP individually and jointly under identical settings. As shown in Table~\ref{tab:ablation}, adding either component consistently improves performance over the baseline, while their combination achieves the best results across all datasets. Such gains validate the complementary roles of spatial measurement calibration and temporal state prediction in cross-embodied online 3D instance segmentation.

\paragraph{Effect of SMC.}
We next decompose SMC in the spatial training stage, measuring single-view 3D instance segmentation accuracy for each configuration. Figure~\ref{fig:ablation}(a) reports a cumulative ablation of local modulation, residual update, and global canonicalization. Local modulation yields the largest gain, identifying query-specific calibration as the primary source of SMC's improvement. The residual update provides an additional gain, consistent with a bounded correction anchored to the raw query. Global canonicalization further improves accuracy by replacing absolute-depth conditioning with an observation-wise scale reference. AP$_{25}$ improves monotonically across all three datasets and peaks with the full SMC, validating the global--local calibration of SMC.

\paragraph{Effect of TSP.}
The ablation in Figure~\ref{fig:ablation}(b) evaluates successive TSP configurations on streaming observations by incorporating state prediction, velocity smoothing, and confidence gating. The largest gains on ClaraVid and SHIFT arise from state prediction, supporting pre-association memory-state prediction as TSP's core mechanism for mitigating temporal shift. The consistent additional gains from velocity smoothing and confidence gating support their complementary roles in stabilizing state evolution and moderating uncertain predictions. On ScanNet, state prediction alone reduces AP$_{25}$ by 0.1 points, whereas the two refinements recover this loss and yield a net gain of 0.2 points, which indicates that the complete TSP design avoids over-reliance on state prediction when motion evidence is weak.

\begin{figure}[t]
  \centering
  \includegraphics[width=1.0\linewidth]{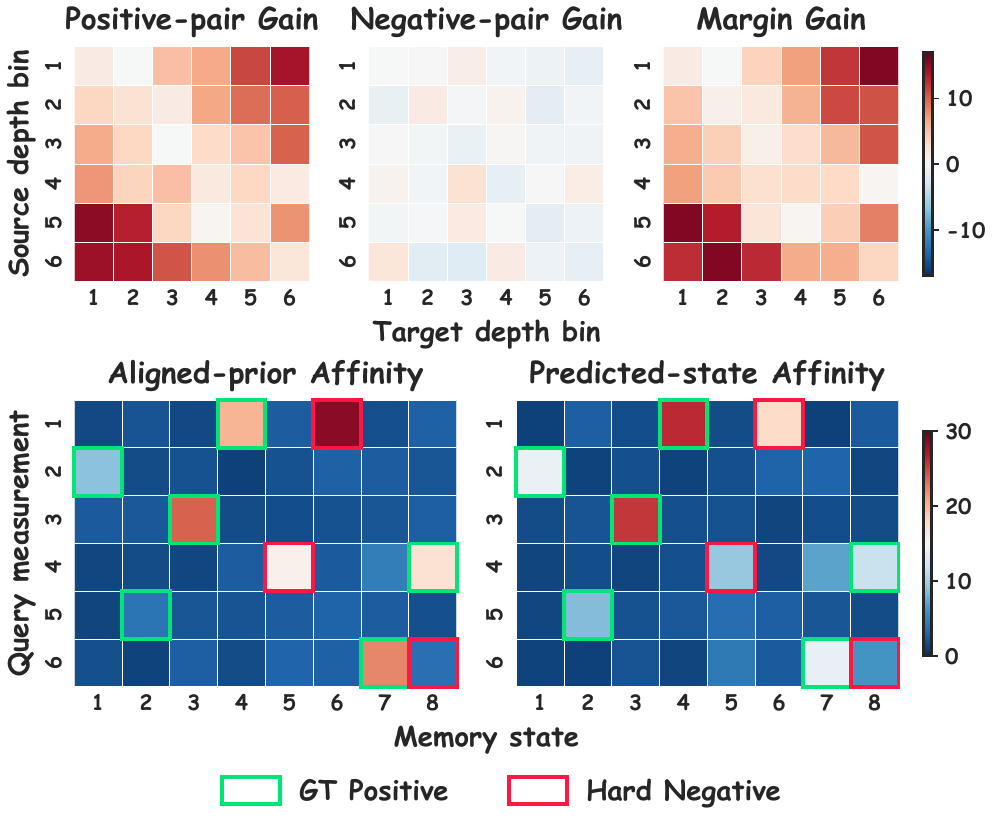}
  \caption{Visualization of the SMC and TSP mechanisms through SMC-induced affinity gains for positive pairs, negative pairs, and their margin (upper), and query-to-memory affinities before and after TSP prediction (lower). Values are reported in units of $10^{-3}$ and $10^{-2}$ from top to bottom.}
  \label{fig:mech}
\end{figure}

\begin{figure}[h]
  \centering
  \includegraphics[width=0.99\columnwidth]{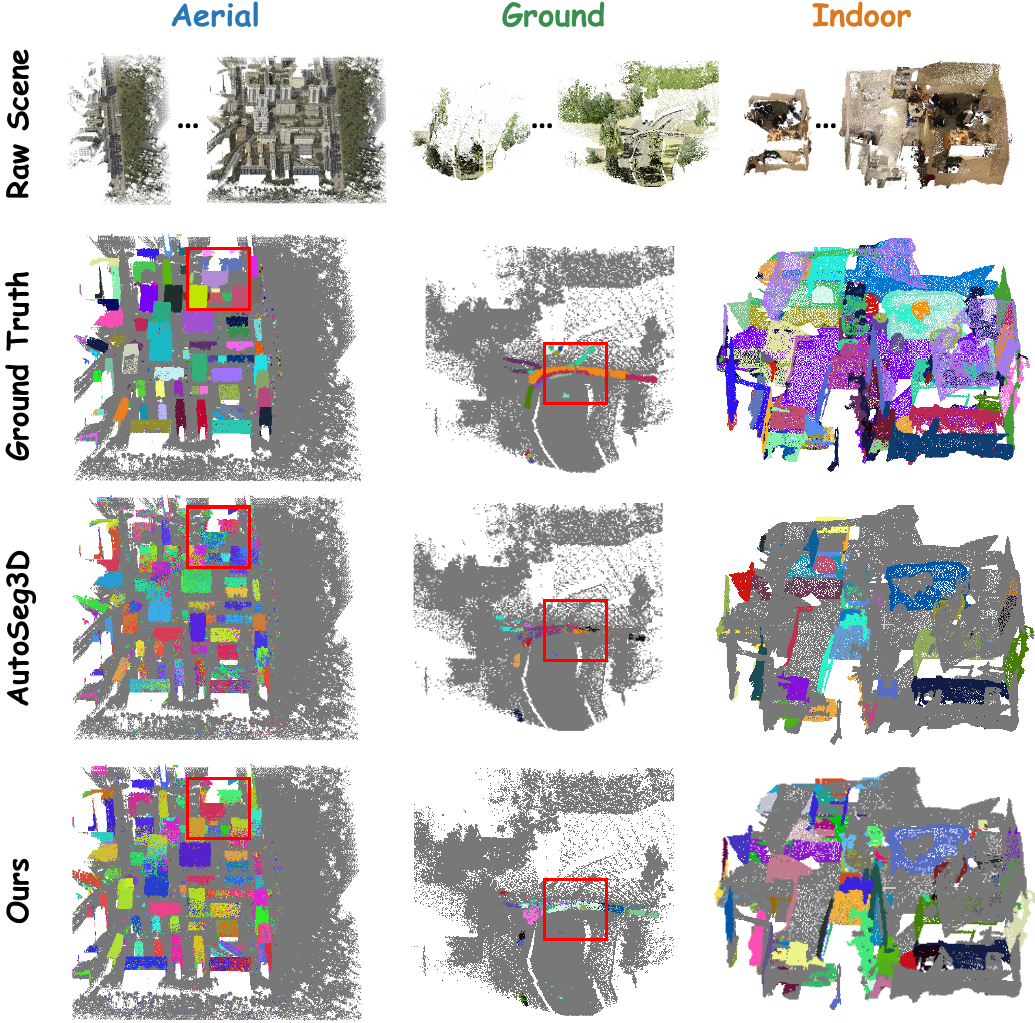}
  \caption{Qualitative comparisons between AutoSeg3D and the proposed CrossSeg3D across embodiment scenarios.}
  \label{fig:results}
\end{figure}

\paragraph{Mechanism Analysis.}

Figure~\ref{fig:mech} visualizes validation-set statistics of SMC affinity gains and TSP query--memory affinities on ClaraVid. The upper matrices average calibration-induced changes in cosine affinity over query pairs, with both axes indexing six equal-frequency depth bins. Positive-pair gains grow with bin separation, whereas negative-pair gains remain near zero. This asymmetry is consistent with SMC's bounded residual mechanism, whose identity path preserves raw query content while the residual calibrates scale variation. The margin gains further indicate improved cross-scale consistency for same-instance measurements without homogenizing distinct queries. For TSP, the lower matrices report mean affinities over role-aligned association events, with current query measurements as rows and memory states as columns. Hard negatives are selected using only aligned-prior affinities. Compared with ego-motion alignment alone, TSP prediction reverses an erroneous ordering between a ground-truth positive and its hard-negative competitor. The corrected ordering and retained dominance of positives support TSP's mechanism of conditioning advection--reaction state prediction on current measurements before association.

\subsection{Qualitative Results}

Across aerial, ground, and indoor scenarios, Figure~\ref{fig:results} compares the segmentation outputs of CrossSeg3D and the strongest baseline, AutoSeg3D. In the boxed aerial region, CrossSeg3D segments distant buildings observed at reduced spatial scales more accurately than AutoSeg3D, illustrating the benefit of SMC's scale calibration. Likewise, in the boxed ground region, CrossSeg3D produces more complete masks for moving objects than AutoSeg3D, supporting TSP's role in compensating for motion-induced temporal shifts. In the indoor scenario, CrossSeg3D also maintains instance boundaries comparable to those of AutoSeg3D, indicating that the unified cross-embodiment design preserves established indoor online 3D instance segmentation performance.

\section{Conclusion}
\label{sec:conclusion}

In this paper, we present \textbf{CrossSeg3D}, a unified framework that empowers cross-embodied online 3D instance segmentation via nonlinear spatiotemporal state estimation over instance memory. Specifically, the SMC maps scale-variant query measurements into a common query space, while the TSP predicts memory states before query-to-memory association. Across embodiments, CrossSeg3D achieves state-of-the-art accuracy, the highest performance retention under unified cross-embodiment training, and competitive efficiency. While the current study focuses on RGB-D perception, future work will explore a more convenient monocular extension and incorporate open-vocabulary capabilities into the instance memory evolution for cross-embodied perception beyond predefined categories.

\section*{Acknowledgments}
This work was supported by the Key Program of Chinese Academy of Sciences under Grants KGFZD-145-25-38 and RCJJ-145-24-13.

\bibliography{aaai2027}

\end{document}